\pdfoutput=1
\documentclass[10pt,twocolumn,letterpaper]{article}

\usepackage[pagenumbers]{cvpr}   %

\usepackage[utf8]{inputenc}
\usepackage[T1]{fontenc}
\usepackage{nicefrac}
\usepackage{microtype}

\IfFileExists{ulem.sty}{\usepackage[normalem]{ulem}}{}

\usepackage{booktabs}
\usepackage{multirow}
\usepackage{makecell}
\usepackage{colortbl}
\usepackage{xcolor}
\usepackage{subcaption}
\usepackage{adjustbox}
\usepackage{wrapfig}   %
\usepackage{needspace} %
\usepackage{tikz}
\usetikzlibrary{shadows}

\definecolor{supportGreen}{RGB}{0,112,60}
\definecolor{counterPurple}{RGB}{112,48,160}

\definecolor{keyFindingBorder}{RGB}{24,91,94}
\definecolor{keyFindingFill}{RGB}{246,248,247}
\newcounter{keyfinding}

\newcommand{\kfitem}[2]{\refstepcounter{keyfinding}%
  \item \textbf{\textit{Finding \thekeyfinding{} (#1):}}~#2}
\newsavebox{\kfbox}
\newcommand{\keyfindings}[1]{%
  \par
  \begin{lrbox}{\kfbox}%
  \begin{tikzpicture}
    \node[
      draw=keyFindingBorder,
      fill=keyFindingFill,
      rounded corners=4pt,
      line width=0.7pt,
      inner xsep=7pt,
      inner ysep=3pt,
      text width=\dimexpr\linewidth-16pt\relax,
      align=left,
      drop shadow={shadow xshift=1pt,shadow yshift=-1pt,opacity=0.16}
    ] {\small\begin{itemize}[leftmargin=*, nosep]#1\end{itemize}};
  \end{tikzpicture}%
  \end{lrbox}%
  \Needspace{\dimexpr\ht\kfbox+\dp\kfbox+\smallskipamount\relax}%
  \smallskip
  \noindent\usebox{\kfbox}%
  \par\smallskip
}
\newlength{\savedcolumnsep}

\usepackage{amsmath}
\usepackage{amssymb}

\usepackage{xspace}
\usepackage{graphicx}
\usepackage{alltt}

\usepackage[most]{tcolorbox}
\definecolor{twiOrange}{HTML}{D84800}
\definecolor{twiBlue}{HTML}{4070A8}
\definecolor{twiTeal}{HTML}{106080}

\newcommand{\centralq}[1]{\begin{center}\itshape\color{twiBlue!60!black}#1\end{center}}

\graphicspath{{./}}

\newcommand{\sone}{\mbox{\textcircled{\scriptsize 1}}}
\newcommand{\stwo}{\mbox{\textcircled{\scriptsize 2}}}
\newcommand{\sthree}{\mbox{\textcircled{\scriptsize 3}}}

\definecolor{cellLowColor}{RGB}{255,229,204}
\definecolor{cellHiColor}{RGB}{204,229,255}

\definecolor{cvprblue}{rgb}{0.21,0.49,0.74}
\usepackage[pagebackref,breaklinks,colorlinks,allcolors=cvprblue]{hyperref}
\hypersetup{pdftitle={Demystifying Thinking With Images},
  pdfauthor={Bingyang Wang, Xinyan Velocity Yu, Yunjie Tian, Haozheng Luo, Di Fu, Nuno Vasconcelos, Yijiang Li}}

\makeatletter
\g@addto@macro\normalsize{%
  \setlength{\abovedisplayskip}{4pt plus 1pt minus 1pt}%
  \setlength{\belowdisplayskip}{4pt plus 1pt minus 1pt}%
  \setlength{\abovedisplayshortskip}{2pt plus 1pt}%
  \setlength{\belowdisplayshortskip}{3pt plus 1pt minus 1pt}}
\renewcommand\paragraph{\@startsection{paragraph}{4}{\z@}%
  {1.4ex \@plus .6ex \@minus .2ex}{-1em}{\normalfont\normalsize\bfseries}}
\makeatother

\def\confName{CVPR}
\def\confYear{2027}

\title{Demystifying Thinking With Images}

\author{%
\textbf{Bingyang Wang}$^{1}$\quad
\textbf{Xinyan Velocity Yu}$^{2}$\quad
\textbf{Yunjie Tian}$^{3}$\quad
\textbf{Haozheng Luo}$^{4}$\\
\textbf{Di Fu}$^{3}$\quad
\textbf{Nuno Vasconcelos}$^{5}$\quad
\textbf{Yijiang Li}$^{5}$\\[0.5em]
$^{1}$Georgia Institute of Technology\quad
$^{2}$University of Southern California\quad
$^{3}$Independent Researcher\\
$^{4}$Northwestern University\quad
$^{5}$University of California, San Diego%
}

\makeatletter
\def\@maketitle{%
  \vbox{%
    \hsize\textwidth
    \linewidth\hsize
    \vskip 0.1in
    \hrule height 4\p@
    \vskip 0.25in
    \vskip -\parskip
    \centering
    {\LARGE\bfseries \@title\par}
    \vskip 0.29in
    \vskip -\parskip
    \hrule height 1\p@
    \vskip 0.09in
    {\normalsize
     \lineskip .5em
     \begin{tabular}[t]{c}\rule{\z@}{24\p@}\@author\end{tabular}\par}
    \vskip 0.3in \@minus 0.1in
  }%
}
\makeatother

\begin{document}
\maketitle

\begin{abstract}
Thinking With Images (TWI)---grounding a region, focusing on it through a
cropped view, and referring to that view in subsequent reasoning---is now a
standard component of multimodal intelligence. With supervised fine-tuning
(SFT) and reinforcement learning (RL), TWI consistently improves
performance across a wide range of benchmarks. Despite its effectiveness,
the mechanism behind these improvements is poorly understood. In this
work, we demystify TWI by systematically ablating each of its components
at test time, during SFT and during RL across three representative frameworks (Thyme SFT, DeepEyes
and Chain-of-Focus), on
thirteen benchmarks and on a set of images evaluated at controlled
resolutions, and further examine the reduced-input RL recipe of
HART. Our findings narrow the scope of this paradigm.
\textbf{(i)} On general benchmarks a trained model is on average at least as
accurate without TWI, and on high-resolution images it retains most of the gain from
grounding alone, without depending on the content of focus.
\textbf{(ii)} Given a minimum input resolution to locate grounding, the performance gain of TWI grows with the resolution gap between the input image and the maximum pixels the focus step can provide.
\textbf{(iii)} Proper crop feedback after grounding during training is required
to improve grounding ability and retain the comparative advantage of TWI on high-resolution benchmarks.
\textbf{(iv)} Current models use grounding regardless of need, with most
grounding done on questions that they already answer correctly.
Finally, controlled changes to training, made one level at a time in Thyme
SFT and in RL with a reduced input, show that training the model to use
grounding only where the input lacks detail reduces grounding with little or no
loss of accuracy. Together, these findings recast TWI as a learned
resolution gap-filling strategy rather than a general reasoning scaffold.
\par\noindent Project page: \href{https://irisicy4.github.io/DemistifyTWI/}{irisicy4.github.io/DemistifyTWI}
\end{abstract}

\section{Introduction}
\label{sec:intro}

\begin{figure}[t]
    \centering
    \includegraphics[width=\linewidth]{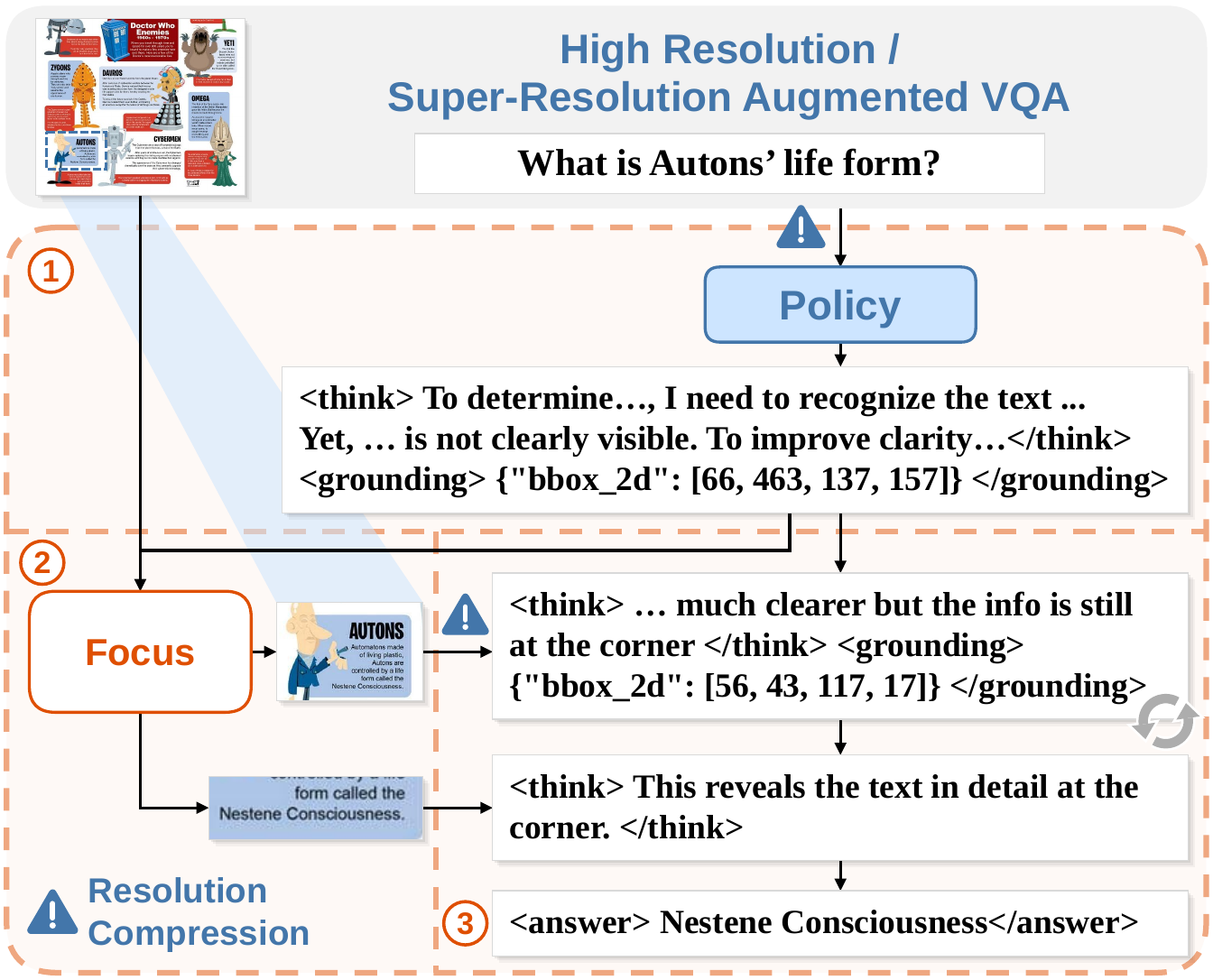}
    \caption{\textbf{One step of Thinking With Images (TWI).}
    During \sone{}~grounding, the model outputs a bounding box for the
    region relevant to the question. During \stwo{}~focus, this region is cropped
    and resized. During \sthree{}~referring, the model receives
    the crop, reasons over it and then answers or begins another step.}
    \label{fig:twi_resolution}
\end{figure}

Humans do not perceive a visually complex image at a single glance. Instead, they scan the image, focus on informative regions, and revisit them as their reasoning unfolds.   In contrast, standard vision-language models (VLMs) encode an entire image into a fixed sequence of visual tokens in a single pass, without the ability to revisit the original image. Inspired by human visual search, \textbf{Thinking With Images} (TWI) introduces multi-turn interactions with the image (Fig.~\ref{fig:twi_resolution}), in which the model identifies a relevant region (grounding), retrieves a cropped view (focus), and conditions subsequent reasoning on that view (referring)~\cite{thyme,vigorl,pixelreasoner}. Trained through supervised fine-tuning (SFT) or reinforcement learning (RL), TWI has demonstrated improvements across VQA, compositional reasoning, spatial reasoning, and fine-grained perception.

Despite these improvements, the underlying mechanisms driving TWI's effectiveness remain poorly understood. TWI consists of three explicit components—grounding, focus, and referring—but also involves many implicit factors that may independently influence performance, such as multi-round interaction and the suppression of distractors outside of the focused region. These factors have distinct design implications: grounding emphasizes precise localization, multi-round interaction enables additional test-time computation, and distractor suppression highlights the importance of coordinating task-relevant from irrelevant visual information toward goal~\cite{luo2025machine}.  Disentangling their contributions is therefore essential not only to understanding why TWI works, but also to guiding the principled design of multimodal reasoning systems. This motivates our central research question:

\centralq{Which components of Thinking With Images drive its observed performance improvements?
}
To answer this question, we systematically investigate three representative TWI frameworks. \textbf{Thyme}~\citep{thyme} generates and executes Python code to crop and manipulate images in a sandboxed environment. \textbf{DeepEyes}~\citep{deepeyes} learns grounding through RL without prior SFT. \textbf{Chain-of-Focus} (CoF)~\citep{cof} combines SFT on agent-generated zoom trajectories across multiple image resolutions with RL to learn when additional visual information is needed. Across these frameworks, we systematically ablate the three components of TWI, multi-round interaction, and the effect of resolution under seven experimental conditions (Fig.~\ref{fig:ladder}). We examine their contributions both at inference time and during SFT and RL training, evaluating performance across 13 benchmarks and conducting a controlled resolution analysis on high-resolution images at 5 different resolutions.

At test time, a trained model needs little of the pipeline
(Section~\ref{sec:inference}). On general benchmarks, single-pass question
answering is $1.38\%$ more accurate on average than the full TWI pipeline, and
replacing the content of focus with another image, even a black one, leaves
accuracy almost unchanged. The pipeline is better only on high-resolution
benchmarks, where grounding alone retains most of its gain. On the same
images at controlled resolutions, the improvement from TWI grows with
the resolution gap between the input and the crop unless the input resolution
becomes excessively low (Section~\ref{sec:res_gap}). Most grounding steps are made on questions that the model
already answers correctly (Section~\ref{sec:tool_calls}). Training with each condition shows
that the role of focus is established during training
(Section~\ref{sec:training}). Proper crop feedback after grounding during training is required to
retain the comparative advantage of TWI on high-resolution benchmarks. On
these benchmarks, replacing focus costs more in training than at test time. Direct changes to the resolution
support this account (Section~\ref{sec:intervention}). Super-resolution
does not help TWI in particular, and reducing the input of every training
question encourages the model to ground more often but not necessarily
more accurately. Finally, controlled changes to training,
made one level at a time in Thyme SFT and in RL in the setting of
HART~\citep{yang2026hart}, show that training the model to use grounding
only where the input lacks detail reduces grounding with little or no loss
of accuracy (Section~\ref{sec:samples}).

Together, these findings suggest that TWI is better understood as a learned resolution gap-filling strategy than as a general-purpose reasoning scaffold. Its effectiveness depends on selecting regions that reveal additional task-relevant visual information and training the model to leverage this evidence for subsequent reasoning.

\section{Related Work}
\label{sec:related}

Multimodal large language models (MLLMs) connect a pretrained language model
to a vision encoder~\citep{flamingo,blip2,llava,internvl} and, as in the
Qwen-VL series~\citep{qwen2vl,qwen25vl}, perform strongly on visual question
answering, document understanding and multimodal reasoning. They encode the
image once under a fixed budget of visual tokens, however, so detail lost in
encoding cannot be recovered during reasoning.

Thinking With Images (TWI)~\citep{openai2025thinking} addresses this
limitation by allowing the model to ground a region, receive its crop and
reason over it across one or more rounds. Early methods learned this behaviour from
supervised trajectories~\citep{wu2023vguidedvisualsearch,cogcom,llavplus,cmmcot}. Following the
success of reinforcement learning (RL) for reasoning in
language~\citep{Guo_2025}, recent frameworks train TWI with outcome rewards.
DeepEyes~\citep{deepeyes} learns grounding through RL alone,
ViGoRL~\citep{vigorl} anchors each reasoning step to a point in the image,
Chain-of-Focus~\citep{cof} uses grounding adaptively, and
Thyme~\citep{thyme} crops and processes images through executable code.
Other work extends the visual operations available during
reasoning~\citep{pixelreasoner,subagent,lookback}, and related methods
provide high-resolution input only on
demand~\citep{visionthink,awares,yang2026hart}.

Why TWI improves accuracy is less understood. Method papers ablate their own
design choices~\citep{cmmcot}, and two concurrent studies question
whether the gains depend on the returned images.
\citet{yang2026interleaved} attribute much of the improvement to changes in language generation induced
by fine-tuning, and \citet{ma2026what} find that the gains of crop-based RL
are largely intrinsic to the model. We complement these studies by ablating
each component of the TWI step and multi-round interaction at test time,
during SFT and during RL across three frameworks, and by varying the
resolution of the input image and of the crop on identical images.

\section{Preliminaries}
\label{sec:method}

\subsection{Thinking with Images}
\label{sec:twi_loop}

We study a vision-language model $\Phi$ that is trained to execute
Thinking With Images (TWI) during inference. Given an image $I$ and a
question $q$, a \emph{TWI step} consists of three sequentially dependent
components (Fig.~\ref{fig:twi_resolution}), which we use as the units of
analysis throughout.

\noindent\textbf{\sone{}~Grounding.}
$\Phi$ outputs a bounding box $b=(x_1,y_1,x_2,y_2)$ for the region that
contains the evidence relevant to $q$.

\noindent\textbf{\stwo{}~Focus.}
Focus cuts the region $b$ from an image and resizes it into the crop
$C$, which determines the content of the returned image.

\noindent\textbf{\sthree{}~Referring.}
The crop $C$ is returned to $\Phi$ as an additional input image, and
$\Phi$ conditions its subsequent reasoning on it.

\paragraph{Multi-round interaction.}
After referring, $\Phi$ either answers or begins another step, so a
trajectory contains one or more steps, each adding a round to the
conversation. Multi-round interaction is therefore a property of the
trajectory rather than a component of the step. It can affect accuracy
independently of the three components, for example by adding test-time
computation, and we control it as a separate factor
(Section~\ref{sec:ladder}).

\paragraph{Resolution of the input.}
Human visual search is commonly attributed to limited resolution, as
acuity is highest at the fovea and falls steeply with
eccentricity~\citep{curcio1990human,strasburger2011peripheral}. A location
is first selected from the coarse peripheral view and then
fixated~\citep{land1999motion,findlay2003active}. In TWI, grounding
similarly selects a region from the input image before focus and referring
supply its detail. We therefore examine how resolution affects
TWI. We can vary the resolution of the input image used to select the region
and that of the image $S$ from which focus cuts the crop. With
$R_\text{in}$ and $R_\text{crop}$ the functions that resize an image to the
pixel budget of the model, one TWI step is
\begin{align}
  b &= \Phi\big(q,\, R_\text{in}(I)\big), && \text{\sone{}~grounding} \label{eq:ground}\\
  C &= R_\text{crop}(S_b), && \text{\stwo{}~focus} \label{eq:crop}\\
  a &= \Phi\big(q,\, R_\text{in}(I),\, b,\, C\big), && \text{\sthree{}~referring} \label{eq:answer}
\end{align}
where $S_b$ is the region $b$ of $S$, and $a$ is the answer or the next
grounding. We call $R_\text{in}(I)$ the \emph{input image} and $C$ the
\emph{crop}. By default $S=I$, so that when $I$ exceeds the pixel budget
the crop retains detail that the input image has lost. If $S$ is the input
image itself, focus enlarges the region but adds no detail. We lower the
input resolution while the crop is still cut from $I$
(Sections~\ref{sec:reduced_input} and~\ref{sec:selective}), raise either resolution by upscaling
(Section~\ref{sec:sr_aug}), and lower both by downscaling $I$
(Section~\ref{sec:res_sweep}). The two resolutions give one question for
grounding and one for focus.
\textbf{(Q1, grounding)}~How much detail must the input image retain for
the model to locate the evidence?
\textbf{(Q2, focus)}~Does the crop help because its source contains detail
that the input image lacks, or would any returned image serve as well?

\subsection{Ablation Conditions}
\label{sec:ladder}

\begin{figure}[!htb]
    \centering
    \includegraphics[width=.9\linewidth]{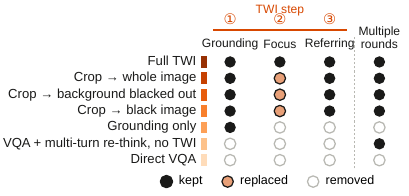}
    \caption{\textbf{Ablation conditions.} Seven conditions gradually simplify the full TWI pipeline to direct VQA. Each row indicates whether the three components of a TWI step and multi-round interaction are kept, replaced, or removed. The same shading is used to represent these conditions in Fig.~\ref{fig:training}.}
    \label{fig:ladder}
\end{figure}

Figure~\ref{fig:ladder} lists the seven conditions, ordered from the full
TWI pipeline to direct VQA. Three conditions replace focus while keeping referring. They return the
whole input image (\emph{crop\,$\rightarrow$\,whole image}), the input
image with everything outside the box blacked out
(\emph{crop\,$\rightarrow$\,background blacked out}), or a black image of
the same size as the crop (\emph{crop\,$\rightarrow$\,black image}). The second
keeps the selected region without enlarging it, and the third removes all
visual content. Together they address Q2. \emph{Grounding only} keeps grounding but removes focus and referring. The
model states the region but receives no image, and answers in a single
pass for Thyme SFT and after its grounding step for DeepEyes. \emph{VQA +
multi-turn re-think, no TWI} removes all three components but lets the
model reason over further rounds (\emph{re-think} for short), as many as
the full pipeline for CoF and until it stops for DeepEyes. It tests
multi-round interaction. \emph{Direct VQA} is single-pass question
answering. We apply each
condition at test time to a trained model, and during supervised
fine-tuning (SFT) or reinforcement learning (RL) from the first training
step. A training run shares the base checkpoint, training data and
training budget with the full pipeline of the same framework.

\subsection{Measuring the Effect of a Condition}
\label{sec:res_strat}

We measure the effect of a condition by the difference in accuracy between
two conditions. With $\text{Acc}(\mathbf{M},\mathcal{B})$ the accuracy of
condition $\mathbf{M}$ on benchmark $\mathcal{B}$,
\begin{equation}
  \Delta(\mathbf{M}_i,\mathbf{M}_j;\mathcal{B}) \;\triangleq\;
  \text{Acc}(\mathbf{M}_i,\mathcal{B}) - \text{Acc}(\mathbf{M}_j,\mathcal{B})
  \label{eq:base_gain}
\end{equation}
is the effect of what $\mathbf{M}_i$ keeps and $\mathbf{M}_j$ removes or
replaces. 

\subsection{Experimental Setup}
\label{sec:setup}

\paragraph{Frameworks.}
We study the Qwen2.5-VL-7B~\citep{qwen25vl} versions of
Thyme~\citep{thyme}, DeepEyes~\citep{deepeyes} and Chain-of-Focus
(CoF)~\citep{cof}. Sections~\ref{sec:reduced_input}
and~\ref{sec:selective} also use HART~\citep{yang2026hart}, which trains
the same base model with RL on a reduced-resolution input and forces grounding
on every question. The reproduction of each framework is in
App.~\ref{app:repro}.

\paragraph{Benchmarks.}
We evaluate thirteen benchmarks through VLMEvalKit~\citep{duan2024vlmevalkit}.
In decreasing order of mean image area $\rho$, these are HRBench8K and
HRBench4K~\citep{10.1609/aaai.v39i8.32852}, MME-RealWorld-Lite~\citep{mmerealworld},
V*Bench~\citep{wu2023vguidedvisualsearch}, RealWorldQA~\citep{xai2024realworldqa}, MMVet~\citep{3692070.3694451},
MMMU~\citep{mmmu}, MathVista~\citep{mathvista},
MathVision~\citep{mathvision}, POPE~\citep{li2023evaluating},
SEED-Bench~\citep{seedbench}, MMStar~\citep{mmstar} and MMBench~\citep{mmbench}. The first four, with
$\rho$ between $3.5$ and $38.7$ megapixels, form the \emph{high-resolution}
benchmarks and the other nine the \emph{general} benchmarks. For the ablations we use a
fixed sample of $300$ questions per benchmark, and the full sets of
V*Bench ($191$ questions) and MMVet ($218$), as listed in
App.~\ref{app:bench}. The reproductions in App.~\ref{app:repro} use the
full benchmark sets. For the controlled-resolution
experiments we take every single-image question whose image has a long
side of at least $7{,}680$~px, which gives $2{,}105$ questions from
HRBench8K, MMT-Bench~\citep{ying2024mmtbench},
CoreCognition~\citep{li2025core}, XLRS-Bench-lite~\citep{wang2025xlrs} and
InfoVQA~\citep{mathew2021infographicvqa}, and downscale each image with
Lanczos resampling to a long side of $256$, $512$, $1{,}024$, $3{,}840$ and
$7{,}680$~px.

\paragraph{Training and evaluation.}
The training analysis trains Thyme SFT, DeepEyes and CoF under each
condition with the released recipe of the framework. Thyme SFT is trained
from the base model with the SFT stage of Thyme only, DeepEyes with RL from
the base model, and CoF with RL from its released SFT checkpoint. Models
trained with only the image returned by focus changed are evaluated with the full
pipeline, and models trained with a changed grounding format in the setting they
were trained for. Every difference
$\Delta$ is computed within a framework. For HART we reproduce the RL stage
and evaluate it on MME-RealWorld-Lite and TreeBench~\citep{wang2026treebench}.
Hyperparameters and seeds are given in
App.~\ref{app:repro}.

\section{Inference-Time Analysis}
\label{sec:inference}

We start by removing components of the TWI pipeline from trained models at
test time and measuring where accuracy drops. If a component helps as a
general reasoning procedure, removing it should reduce accuracy on all
benchmarks. If it helps by supplying additional pixels, removing it should
reduce accuracy only where the input image lacks the required detail.

\subsection{Removing Components at Test Time}
\label{sec:eval_main}

\paragraph{Setup.}
We evaluate the trained models of Section~\ref{sec:setup} under the
conditions of Fig.~\ref{fig:ladder} without further training.

\begin{figure}[!htb]
    \centering
    \includegraphics[width=\linewidth]{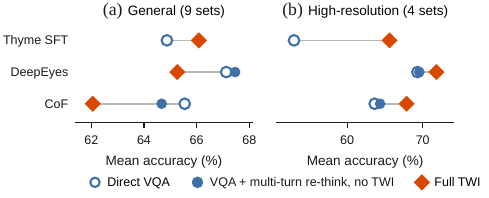}
    \caption{\textbf{Mean accuracy of direct VQA, multi-round reasoning
    without TWI, and the full TWI pipeline at test time.} (a)~The
    nine general benchmarks.
    (b)~The four high-resolution benchmarks.}
    \label{fig:levels}
\end{figure}

\paragraph{On general benchmarks, TWI provides no accuracy gain on average.}
On the nine general benchmarks, direct VQA is $1.38\%$ more accurate
than the full pipeline when averaged over the three frameworks
(Fig.~\ref{fig:levels}(a)). It also outperforms the full pipeline for both
DeepEyes and CoF individually.
The full pipeline is better only on the four high-resolution benchmarks
(Fig.~\ref{fig:levels}(b)), where it exceeds direct VQA by $6.45\%$ on
average and by $12.62\%$ for Thyme SFT. Further rounds of reasoning without
TWI raise accuracy over direct VQA by less than $1.00\%$ for DeepEyes and
CoF, so the advantage on large images does not come from additional rounds
of reasoning.

\begin{figure}[!htb]
    \centering
    \includegraphics[width=\linewidth]{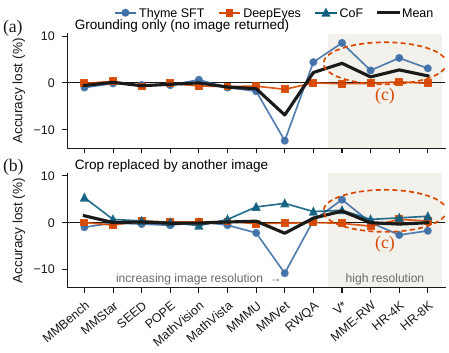}
    \caption{\textbf{Accuracy lost when a component is removed from a trained
    checkpoint at test time, on thirteen benchmarks ordered by mean image
    area.} (a)~Removing referring leaves grounding without a returned image.
    (b)~Replacing focus returns the whole image for Thyme SFT and DeepEyes,
    or a black image for CoF. (c)~The four
    high-resolution benchmarks (shaded).}
    \label{fig:stages}
\end{figure}

\begin{figure}[!htb]
    \centering
    \includegraphics[width=\linewidth]{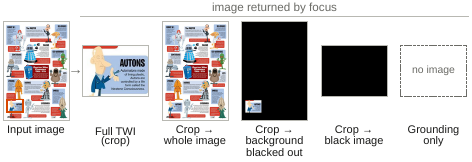}
    \caption{\textbf{Example of the image returned under each ablation
    condition.}}
    \label{fig:substitutes}
\end{figure}

\paragraph{A trained model does not need the content of focus.}
We next keep grounding and remove referring or replace focus
(Fig.~\ref{fig:stages}). On the general benchmarks, accuracy is $0.90\%$ higher on average when no
image is returned and changes by $0.04\%$ when the crop is replaced. On
these benchmarks the answer of a trained model depends little on the image
that focus returns. A trained model reaches nearly the same accuracy with all three
replacements of Fig.~\ref{fig:substitutes}.
Averaged over frameworks, no replacement changes accuracy by more than
$0.95\%$ on either group of benchmarks, and for Thyme SFT and DeepEyes the
three differ by at most $1.07\%$ on the high-resolution benchmarks. A
trained model therefore depends little on the content of focus.

\paragraph{The exception is the high-resolution benchmarks.}
Accuracy changes only for the largest images (region~(c) in
Fig.~\ref{fig:stages}). There, returning no image reduces accuracy by
$2.44\%$ on average. Thyme SFT, the most affected framework, loses $4.92\%$
across the four benchmarks and $8.55\%$ on V*Bench, whereas effect on DeepEyes is
insignificant. Grounding alone therefore retains most of the advantage of the
full pipeline over direct VQA on these benchmarks, $7.71\%$ of $12.62\%$
for Thyme SFT and all of it for DeepEyes. To separate resolution from task and
image source, we next keep the images fixed and vary only their
resolution.

\subsection{Same Images at Controlled Resolutions}
\label{sec:res_sweep}

\paragraph{Setup.}
On the controlled-resolution set of Section~\ref{sec:setup} we evaluate
Thyme SFT, DeepEyes and CoF at each of the five input sizes with and without
TWI, so that $\Delta$ between the two
is measured on identical image--question pairs.
We report results on the $151$ single-scene target-search questions from
HRBench8K, the same task as the high-resolution benchmarks of
Section~\ref{sec:eval_main}.

\begin{figure}[!htb]
    \centering
    \includegraphics[width=\linewidth]{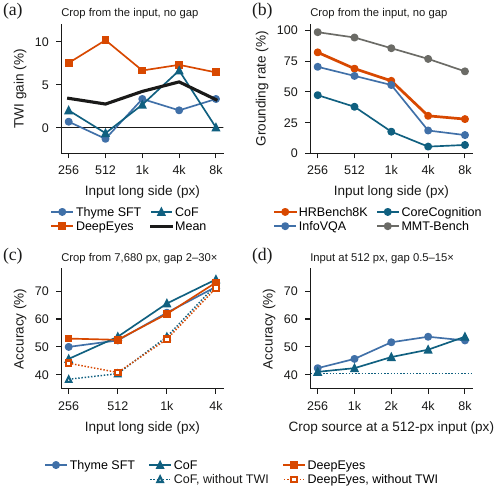}
    \caption{\textbf{TWI gain, grounding rate and accuracy on the same
    images at controlled resolutions.}  (a)~Gain of the full TWI pipeline over the same model without TWI on single-scene target-search high-resolution questions, with focus cutting the region from the input image itself.
    (b)~Percentage of questions on which CoF uses grounding, for four
    benchmarks of the controlled-resolution set. (c)~Accuracy on the questions
    of (a) with focus cutting every region from the $7{,}680$-px original and varying input resolution. (d)~Accuracy
    at a $512$-px input with focus cutting every region from a copy of the image at a varying resolution.}
    \label{fig:sweep}
\end{figure}

\begin{figure*}[t]
    \centering
    \includegraphics[width=0.94\textwidth]{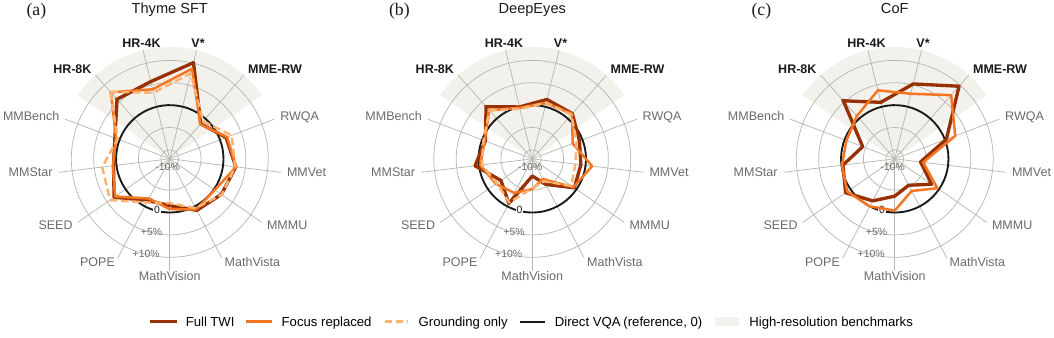}
    \caption{\textbf{Accuracy of trained variants relative to the
    direct-VQA model of the same framework, on thirteen benchmarks.}
    (a)~Thyme SFT. (b)~DeepEyes. (c)~CoF. Focus replaced is the mean over the
    replacements trained for the framework, and grounding only is trained for
    Thyme SFT and DeepEyes.}
    \label{fig:training}
\end{figure*}

\paragraph{The gain from TWI depends on the input size.}
With image content fixed, TWI gives a positive gain on single-scene
target search at every input size, between $2.72\%$ and $5.30\%$ when
averaged over frameworks (Fig.~\ref{fig:sweep}(a)). The gain is not uniform
across sizes. Thyme SFT and CoF gain almost nothing from TWI at $256$ and
$512$~px ($0.17\%$ on average) and gain clearly from $1{,}024$~px upward
($2.98\%$), whereas DeepEyes, which uses grounding on nearly every
question (Section~\ref{sec:tool_calls}), gains at all sizes. The small gain of Thyme SFT and CoF at the two
smallest sizes raises the question of what focus can contribute when the
input image has low resolution.

\subsection{Resolution Gap}
\label{sec:res_gap}

\paragraph{TWI gains more as the resolution gap widens, given a minimum input resolution for grounding decision.}
We call the image from which focus cuts the region the crop source, and the
long side of the crop source divided by that of the input \textit{the resolution gap}.
We vary this gap in two ways on the high resolution questions of
Section~\ref{sec:res_sweep}. Keeping the crop source at $7{,}680$~px, reducing
the input from $3{,}840$ to $512$~px (widening the gap from $2\times$ to
$15\times$) raises the gain over the same model without TWI from
$1.99\%$ to $13.25\%$ for CoF and from $1.99\%$ to $11.70\%$ for
DeepEyes. At $256$~px ($30\times$) the gain falls back to $7.28\%$ and $8.83\%$
(Fig.~\ref{fig:sweep}(c)).
An input this small is likely lacking visual information for the model to locate the target and identify area of grounding despite more attempts. CoF makes more grounding steps per question at $256$~px than at $512$~px. Keeping
the input at $512$~px, enlarging the crop source from $256$ to $7{,}680$~px
(widening the gap from $0.5\times$ to $15\times$) raises the gain of CoF from
$0.66\%$ to $13.25\%$ (Fig.~\ref{fig:sweep}(d)).

\subsection{Unnecessary Grounding at Test Time}
\label{sec:tool_calls}

The preceding subsections measure what TWI adds to accuracy. We now
examine when a trained model uses grounding. CoF uses it less often as
the input gets larger (Fig.~\ref{fig:sweep}(b)), and DeepEyes uses it on
nearly every question at every input size.

\begin{table}[!htb]
\centering
\small
\setlength{\tabcolsep}{3pt}
\caption{\textbf{Grounding on questions that are already answered
correctly without TWI.} Grounded questions, percentage of questions with
grounding. Already correct, percentage of the grounded questions that the same
model or the untuned base model answers correctly without TWI.}
\label{tab:unnecessary_calls}
\adjustbox{max width=\linewidth}{%
\begin{tabular}{l c cc}
\toprule
 & \textbf{Grounded} & \multicolumn{2}{c}{\textbf{Already correct without TWI (\%)}} \\
\cmidrule(lr){3-4}
\textbf{Framework} & \textbf{questions (\%)} & same model & base model \\
\midrule
Thyme (SFT) & 73.47 & 61.45 & 68.59 \\
DeepEyes (RL) & 100.00 & 73.97 & 71.13 \\
CoF (RL after SFT) & 40.33 & 74.33 & 70.93 \\
\bottomrule
\end{tabular}

}
\end{table}

\paragraph{Most grounding steps are made on questions that do not need them.}
A grounding step is unnecessary when the question is already answered correctly
without TWI. Table~\ref{tab:unnecessary_calls} records how often this
happens. Without TWI, Thyme SFT answers $61.45\%$ of its grounded questions
correctly, DeepEyes $73.97\%$ and CoF $74.33\%$.
CoF uses grounding on fewer questions than Thyme SFT, yet a larger
share of its grounding is unnecessary, and DeepEyes uses it on nearly every question. For Thyme SFT, TWI
turns $17.32\%$ of its grounded questions from wrong to right and $2.64\%$ from
right to wrong.

\keyfindings{%
\kfitem{TWI Is Not Needed on General Benchmarks}{On general benchmarks,
direct VQA is on average at least as accurate as the full pipeline, which
is better only on high-resolution images.}
\kfitem{Focus and Referring}{In a trained model, replacing the content of
focus changes accuracy little, and removing referring lowers accuracy only
on high-resolution benchmarks, mainly for Thyme SFT.}
\kfitem{Resolution Gap}{The improvement from TWI grows with the
resolution gap until the input resolution becomes excessively low.}
\kfitem{Unnecessary Grounding}{Most grounding steps are made on questions that
the model answers correctly without TWI.}
}

\section{Training-Time Analysis}
\label{sec:training}

The results of Section~\ref{sec:inference} suggest that TWI improves accuracy by giving the model access
to higher-resolution evidence under two conditions, one for each question
of Section~\ref{sec:twi_loop}. (i)~The input image $R_\text{in}(I)$ must
retain enough detail for the model to locate the evidence (Q1). (ii)~The
crop $C$ must then provide detail that the input image does not contain
(Q2). We hypothesize that the two conditions determine when TWI is
beneficial, and that the model acquires this benefit during training. Once
it is trained, the grounded region stated in the conversation is largely sufficient, which is why replacing focus or removing referring
costs little, and grounding becomes a rigid behaviour that causes
unnecessary grounding steps. This section tests the role of focus in
training, and Section~\ref{sec:intervention} changes the
resolution directly.

\label{sec:sft_main}

\paragraph{Setup.}
Each framework is trained with its released recipe once per applicable
condition of Fig.~\ref{fig:ladder}. We compare the full-pipeline, focus-replaced and
grounding-only models with the direct-VQA model of the same framework,
which never uses TWI, and report the difference in accuracy, so that
the direct-VQA model lies at zero in Fig.~\ref{fig:training}. ``Focus
replaced'' is the mean over the replacements of Section~\ref{sec:ladder}
trained for each framework.

\paragraph{Training without focus keeps only part of the gain.}
\label{sec:rl_main}
Figure~\ref{fig:training} shows every trained model relative to the direct-VQA
model. On the high-resolution benchmarks, averaged
over the three frameworks, the full pipeline is $4.00\%$ above the
direct-VQA model, the focus-replaced models $3.16\%$ and the
grounding-only models $2.77\%$. How much is lost varies between
frameworks, and the focus-replaced models range from $1.13\%$ to
$4.72\%$ above the direct-VQA model.

\paragraph{The high-resolution benchmarks are especially affected.}
On the general benchmarks every variant, including the full pipeline, is on
average below the direct-VQA model ($-1.21\%$, $-0.76\%$ and $-0.47\%$),
so the conditions differ only where the answer depends on detail that the
input image lacks. Training therefore makes focus matter on large images
and not elsewhere.

\begin{figure}[!htb]
    \centering
    \includegraphics[width=\linewidth]{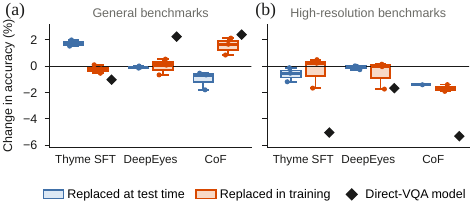}
    \caption{\textbf{Change in accuracy when the content of focus is
    replaced (with the whole image, the background blacked out or a black
    image) at test time or in training.} (a)~General and
    (b)~high-resolution benchmarks. Each box summarises the replacements of
    Section~\ref{sec:ladder} for one framework, and each dot is one
    replacement. Each diamond is the direct-VQA model, trained without any
    of the three components, against the full-pipeline model.}
    \label{fig:timing}
\end{figure}

\paragraph{Replacing focus costs more in training than at test time.}
Figure~\ref{fig:timing} compares each replacement at test time and in
training. On the high-resolution benchmarks a replacement changes accuracy
by $-0.50\%$ on average when it is applied to a trained model (between
$-1.40\%$ and $+0.03\%$) and by $-0.84\%$ when it is applied from the first
training step (between $-1.90\%$ and $+0.50\%$,
Fig.~\ref{fig:timing}(b)). On the general benchmarks the replacements
change accuracy in both directions, by $+0.22\%$ at test time and
$+0.44\%$ in training on average (Fig.~\ref{fig:timing}(a)). A model trained with focus can therefore answer without it, whereas a model trained without
focus loses part of what focus provides.

\paragraph{Grounding after SFT is similar to grounding after RL.}
We compare the predicted boxes of SFT and RL checkpoints with the target
regions annotated in V*Bench. On the
questions for which it uses grounding, the
released CoF SFT checkpoint overlaps the target with a mean IoU of $0.503$,
and the released CoF RL checkpoint with $0.499$. When the boxes are shuffled
across questions the mean IoU is below $0.01$, so both models locate the
target. The released Thyme SFT and RL checkpoints show the same pattern. The first
grounded region contains the centre of the target (the centre measure) in $60.54\%$ of the grounded
questions after SFT and in $58.33\%$ after RL, compared with less than
$1.00\%$ for a region of the same size placed at random. On average, RL therefore
changes grounding little after SFT.

\keyfindings{%
\kfitem{Training Without Focus}{Proper crop feedback after grounding call during training is required to retain TWI model's comparative advantage to without TWI on high-resolution benchmarks.}
\kfitem{Test Time and Training Time}{Replacing focus costs more in training than at test time on high-resolution benchmarks. Better learned grounding chain-of-thought helps despite not receiving the corresponding crop feedback.}
}

\section{Direct Manipulation of the Resolution}
\label{sec:intervention}

Sections~\ref{sec:inference} and~\ref{sec:training} tie the benefit of TWI
to resolution. The gain appears on high-resolution benchmarks, a trained
model depends little on the content of focus, and training without
focus loses part of the gain. We now change the resolution directly. The two
interventions of this section rest on different reasoning. Super-resolution
supplies more pixels. If focus helps by supplying
resolution, then supplying resolution in another way should have a similar
effect, and the hypothesis of Section~\ref{sec:training} predicts that
it should help at the input image rather than at the crop. Because this intervention changes what the model can see, we apply it to
trained models at test time. Down-sampling has a different
aim. It does not help the model to see. It removes detail from the input
image during training, so that focus is the only way to obtain the
evidence and the model has a reason to learn to use grounding. It is
therefore applied only during training, and the resulting model is
evaluated on unchanged images.

\subsection{Super-Resolution at Test Time}
\label{sec:sr_aug}

\paragraph{Setup.}
On the $191$ questions of V*Bench we first downscale every image to a long
side of $256$, $512$ or $1{,}024$~px and then apply a $4\times$ upscale,
with Swin2SR~\citep{swin2sr} or a bicubic resize, either to the input
image $R_\text{in}(I)$ or only to the returned crops
$C$. We evaluate the DeepEyes and CoF
pipelines and, for comparison, the base model without TWI on the same
inputs, and report averages over the three sizes (App.~\ref{app:sr_settings}).

\begin{figure}[!htb]
    \centering
    \includegraphics[width=\linewidth]{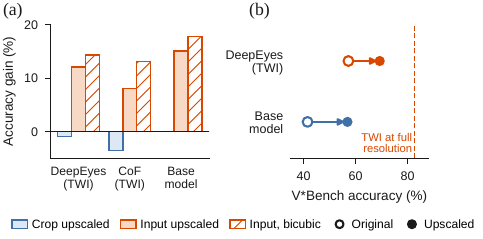}
    \caption{\textbf{Effect of $4\times$ upscaling on V*Bench, averaged
    over three input sizes.} (a)~Accuracy gain from upscaling the
    returned crops or the input image, for two TWI models and for the base
    model without TWI. For CoF the input treatment also upscales the crops.
    (b)~Accuracy of DeepEyes and of the base model before and after
    the input is upscaled. The dashed line is DeepEyes at full resolution.}
    \label{fig:sr}
\end{figure}

\paragraph{Super-resolution does not help TWI.}
Upscaling the crops lowers accuracy by $0.87\%$ for DeepEyes and by
$3.49\%$ for CoF (Fig.~\ref{fig:sr}(a)). Upscaling the input image improves DeepEyes by $12.04\%$, and upscaling
both the input and the crops improves CoF by $8.03\%$, but upscaling the
input improves the
base model without TWI by $15.01\%$, more than either TWI model. A
bicubic resize to the same size matches or exceeds Swin2SR in $11$ of the
$12$ input conditions (hatched bars in Fig.~\ref{fig:sr}(a)). The gain is
therefore an effect of the number of pixels in the input image, which a
model without TWI receives as well. It comes neither from TWI nor
from detail restored by the super-resolution model. Upscaling does not recover the accuracy achieved with full-resolution
input. DeepEyes reaches $69.28\%$ on the upscaled input, compared with
$82.72\%$ at full resolution (Fig.~\ref{fig:sr}(b)).

\subsection{Training on Down-Sampled Input}
\label{sec:reduced_input}

\paragraph{Forcing grounding on every question enlarges the boxes.}
During RL, HART~\citep{yang2026hart} gives every training question a
reduced-resolution input and forces grounding, with focus cutting the region from the
high-resolution image. Its reported grounding gain of $+25.20\%$ (from $50.20\%$ to $75.40\%$) is
measured as the share of
targets covered by a predicted box, which increases with the size of the
box. %
In our reproduction of its RL stage this share rises from $50.66\%$ to
$68.91\%$, but the mean IoU falls from $0.319$ to $0.238$, so the boxes become
larger rather than more accurate.

\paragraph{Reducing the input of every question teaches grounding, but in an inefficient way.}
We test a similar intervention in Thyme SFT by reducing the input image of
every training record to one quarter of its width and height. Focus
still cuts the region from the full-resolution original
(Fig.~\ref{fig:selective}).
Averaged accuracy over eight benchmarks is $71.02\%$, compared with
$71.50\%$ for the original recipe, but requires more grounding.
The model makes $1.43$ grounding steps per question instead of $0.88$, and its
centre measure (Section~\ref{sec:training}) on V*Bench is $40.64\%$,
compared with $62.43\%$ for the original recipe.

\keyfindings{%
\kfitem{Super-Resolution}{Super-resolution does not help TWI in
particular, since upscaling the input helps the base model at least as
much.}
\kfitem{Reduced Input for All Questions}{Reducing the input of every training question encourages the model to ground
more often but not necessarily more accurately.}
}

\section{Efficiency of TWI}
\label{sec:samples}
\label{sec:selective}

Each grounding step adds a round and an image to the context, so TWI is
efficient only when grounding is used on the questions that need it.
Section~\ref{sec:tool_calls} shows that most grounding is unnecessary. We therefore examine how training determines \emph{when} grounding is used.

\paragraph{Levels of control.}
In every run focus cuts the region from the full-resolution original $I$, so a
reduced input image $R_\text{in}(I)$ is the only change that makes focus add
detail that the input lacks. In Thyme SFT we compare four levels, namely
(i)~the original recipe, (ii)~a reduced input for every training record
(Section~\ref{sec:reduced_input}), (iii)~a reduced input only for the
$80{,}395$ records that use grounding (the questions that cannot be answered as VQA by the model), the other $100{,}237$ records keeping
their full-resolution input and direct answer, and (iv)~the $80{,}395$ hard reduced-input records together with a full-resolution copy of those records that
answers directly, so that the same question appears with and without the
need for grounding (the \emph{paired run}). The reduction ratio is one
quarter of its width and height.
After finding preliminary efficiency of grounding selection, a final (v) experiment treats the model's decision to ground or not as a router and replaces the answers of the
trained model on the questions without grounding by those of the base
model. In the HART setting
every training question already receives a reduced input, and we compare
three levels under RL, namely (i)~the base model, (ii)~the HART recipe, which
forces grounding on every question, and (iii)~optional grounding,
whose reward favours grounding only on the questions that the base model
answers incorrectly on the reduced input.

\begin{figure}[!htb]
    \centering
    \includegraphics[width=\linewidth]{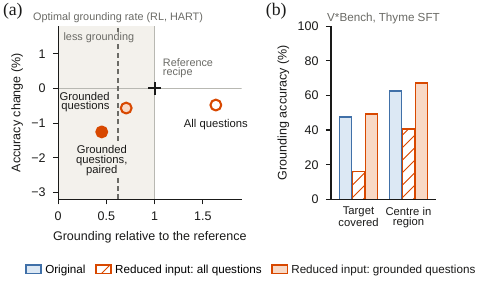}
    \caption{\textbf{Grounding and accuracy at each level of control.} (a)~Change in accuracy against grounding of down-sampled Thyme SFT runs, both relative to the original recipe on the same questions. The dashed line is the grounding rate of the RL model with optional grounding relative to the HART recipe. (b)~Grounding accuracy of the Thyme SFT runs on V*Bench is measured as
    the percentage of questions whose first grounded region covers at least $90\%$ of the annotated target or contains its centre.}
    \label{fig:selective}
\end{figure}

\paragraph{Reducing the input size of grounded questions in Thyme SFT makes grounding more efficient with a
small change in accuracy.}
Figure~\ref{fig:selective}(a) places each model by its grounding and its
accuracy, both relative to its reference recipe. With a reduced input only for grounded questions, Thyme SFT makes $0.62$ grounding
steps per question instead of $0.88$, at an accuracy of $70.93\%$ compared
with $71.50\%$ pooled over eight benchmarks ($105$ questions gained and
$118$ lost, sign-test $p=0.422$). %
Its centre measure ($67.05\%$) is slightly higher than that of the
original recipe, whereas reducing the input of every question lowers it and
increases the number of grounding steps (Fig.~\ref{fig:selective}(b)).

\paragraph{Under RL, optional grounding is more accurate with fewer
grounding steps.}
In the HART setting we evaluate both models with TWI on
MME-RealWorld-Lite and TreeBench, with the answer after grounding
given only the crops, and take accuracy and grounding from the
same runs. The model trained with optional grounding may either answer
directly or ground a region, and during RL it receives a bonus for grounding
on the questions that the base model answers incorrectly on the
reduced input and for answering directly on the other questions. It uses
grounding on $61.92\%$ of the questions and answers $41.74\%$ of them correctly, whereas
the HART recipe (reduce all training data) uses it on $99.96\%$ and answers $34.98\%$
correctly.
The optional grounding also keeps the boxes as small as those of the
base model.

\paragraph{Paired training data of each grounded question with a direct answer can save grounding
most.}
The paired Thyme SFT run uses grounding least. Over seven benchmarks it makes
$0.32$ grounding steps per question, compared with $0.56$ when only the input of
grounded questions is reduced and $0.70$ for the original recipe, at an
accuracy of $70.02\%$ compared with $71.27\%$ ($110$ gained, $135$ lost,
sign-test $p=0.125$). Showing the same question with
and without the need for grounding therefore teaches the model when to use
it.
Replacing its direct answers with those of the base model lowers
accuracy to $67.91\%$ ($-2.11\%$), giving no evidence that the trained
efficient TWI model can gain from a second model for its direct answers.

\keyfindings{%
\kfitem{Which Questions Receive a Reduced Input}{Reducing the input to encourage grounding only for
the training questions that can benefit from it improves test-time
efficiency with little or no loss of accuracy.}
}

\section{Conclusion}
\label{sec:conclusion}

We asked what a model gains when it focuses on a region. Test-time
ablations, training with each condition and direct changes of resolution consistently
indicate that focus supplies resolution needed to learn TWI rather than
an additional reasoning step, and that a trained model retains most of
this gain from grounding alone. The gain appears on high-resolution images and depends on the
resolution gap between the input image and the crop, and
super-resolution does not help TWI in particular. Current models use
grounding on many questions that they already answer correctly, and controlled
changes to the training data show that reducing the input only for the
questions that use grounding improve grounding efficiency with little or no loss of
accuracy.

{
    \small
    \bibliographystyle{ieeenat_fullname}
    \bibliography{main}

\begin{thebibliography}{47}
\providecommand{\natexlab}[1]{#1}
\providecommand{\url}[1]{\texttt{#1}}
\expandafter\ifx\csname urlstyle\endcsname\relax
  \providecommand{\doi}[1]{doi: #1}\else
  \providecommand{\doi}{doi: \begingroup \urlstyle{rm}\Url}\fi

\bibitem[Alayrac et~al.(2022)Alayrac, Donahue, Luc, Miech, Barr, Hasson, Lenc,
  Mensch, Millican, Reynolds, et~al.]{flamingo}
Jean-Baptiste Alayrac, Jeff Donahue, Pauline Luc, Antoine Miech, Iain Barr,
  Yana Hasson, Karel Lenc, Arthur Mensch, Katie Millican, Malcolm Reynolds,
  et~al.
\newblock Flamingo: a visual language model for few-shot learning.
\newblock In \emph{NeurIPS}, 2022.

\bibitem[Bai et~al.(2025)Bai, Chen, Liu, Wang, Ge, Song, Dang, Wang, Wang,
  Tang, Zhong, Zhu, Yang, Li, Wan, Wang, Ding, Fu, Xu, Ye, Zhang, Xie, Cheng,
  Zhang, Yang, Xu, and Lin]{qwen25vl}
Shuai Bai, Keqin Chen, Xuejing Liu, Jialin Wang, Wenbin Ge, Sibo Song, Kai
  Dang, Peng Wang, Shijie Wang, Jun Tang, Humen Zhong, Yuanzhi Zhu, Mingkun
  Yang, Zhaohai Li, Jianqiang Wan, Pengfei Wang, Wei Ding, Zheren Fu, Yiheng
  Xu, Jiabo Ye, Xi Zhang, Tianbao Xie, Zesen Cheng, Hang Zhang, Zhibo Yang,
  Haiyang Xu, and Junyang Lin.
\newblock {Qwen2.5-VL} technical report.
\newblock \emph{arXiv preprint arXiv:2502.13923}, 2025.

\bibitem[Chen et~al.(2024{\natexlab{a}})Chen, Li, Dong, Zhang, Zang, Chen,
  Duan, Wang, Qiao, Lin, and Zhao]{mmstar}
Lin Chen, Jinsong Li, Xiaoyi Dong, Pan Zhang, Yuhang Zang, Zehui Chen, Haodong
  Duan, Jiaqi Wang, Yu Qiao, Dahua Lin, and Feng Zhao.
\newblock Are we on the right way for evaluating large vision-language models?
\newblock In \emph{NeurIPS}, 2024{\natexlab{a}}.

\bibitem[Chen et~al.(2024{\natexlab{b}})Chen, Wu, Wang, Su, Chen, Xing, Zhong,
  Zhang, Zhu, Lu, et~al.]{internvl}
Zhe Chen, Jiannan Wu, Wenhai Wang, Weijie Su, Guo Chen, Sen Xing, Muyan Zhong,
  Qinglong Zhang, Xizhou Zhu, Lewei Lu, et~al.
\newblock {InternVL}: Scaling up vision foundation models and aligning for
  generic visual-linguistic tasks.
\newblock In \emph{CVPR}, 2024{\natexlab{b}}.

\bibitem[Conde et~al.(2022)Conde, Choi, Burchi, and Timofte]{swin2sr}
Marcos~V. Conde, Ui-Jin Choi, Maxime Burchi, and Radu Timofte.
\newblock {Swin2SR}: {SwinV2} transformer for compressed image super-resolution
  and restoration.
\newblock In \emph{European Conference on Computer Vision Workshops (ECCVW)},
  2022.

\bibitem[Curcio et~al.(1990)Curcio, Sloan, Kalina, and
  Hendrickson]{curcio1990human}
Christine~A. Curcio, Kenneth~R. Sloan, Robert~E. Kalina, and Anita~E.
  Hendrickson.
\newblock Human photoreceptor topography.
\newblock \emph{Journal of Comparative Neurology}, 292\penalty0 (4):\penalty0
  497--523, 1990.

\bibitem[Duan et~al.(2024)Duan, Yang, Qiao, Fang, Chen, Liu, Dong, Zang, Zhang,
  Wang, et~al.]{duan2024vlmevalkit}
Haodong Duan, Junming Yang, Yuxuan Qiao, Xinyu Fang, Lin Chen, Yuan Liu, Xiaoyi
  Dong, Yuhang Zang, Pan Zhang, Jiaqi Wang, et~al.
\newblock Vlmevalkit: An open-source toolkit for evaluating large
  multi-modality models.
\newblock In \emph{Proceedings of the 32nd ACM International Conference on
  Multimedia}, pages 11198--11201, 2024.

\bibitem[Findlay and Gilchrist(2003)]{findlay2003active}
John~M. Findlay and Iain~D. Gilchrist.
\newblock \emph{Active Vision: The Psychology of Looking and Seeing}.
\newblock Oxford University Press, 2003.

\bibitem[Guo et~al.(2025)Guo, Yang, Zhang, Song, Wang, Zhu, Xu, Zhang, Ma, Bi,
  Zhang, Yu, Wu, Wu, Gou, Shao, Li, Gao, Liu, Xue, Wang, Wu, Feng, Lu, Zhao,
  Deng, Ruan, Dai, Chen, Ji, Li, Lin, Dai, Luo, Hao, Chen, Li, Zhang, Xu, Ding,
  Gao, Qu, Li, Guo, Li, Chen, Yuan, Tu, Qiu, Li, Cai, Ni, Liang, Chen, Dong,
  Hu, You, Gao, Guan, Huang, Yu, Wang, Zhang, Zhao, Wang, Zhang, Xu, Xia,
  Zhang, Zhang, Tang, Zhou, Li, Wang, Li, Tian, Huang, Zhang, Wang, Chen, Du,
  Ge, Zhang, Pan, Wang, Chen, Jin, Chen, Lu, Zhou, Chen, Ye, Wang, Yu, Zhou,
  Pan, Li, Zhou, Wu, Yun, Pei, Sun, Wang, Zeng, Liu, Liang, Gao, Yu, Zhang,
  Xiao, An, Liu, Wang, Chen, Nie, Cheng, Liu, Xie, Liu, Yang, Li, Su, Lin, Li,
  Jin, Shen, Chen, Sun, Wang, Song, Zhou, Wang, Shan, Li, Wang, Wei, Zhang, Xu,
  Li, Zhao, Sun, Wang, Yu, Zhang, Shi, Xiong, He, Piao, Wang, Tan, Ma, Liu,
  Guo, Ou, Wang, Gong, Zou, He, Xiong, Luo, You, Liu, Zhou, Zhu, Huang, Li,
  Zheng, Zhu, Ma, Tang, Zha, Yan, Ren, Ren, Sha, Fu, Xu, Xie, Zhang, Hao, Ma,
  Yan, Wu, Gu, Zhu, Liu, Li, Xie, Song, Pan, Huang, Xu, Zhang, and
  Zhang]{Guo_2025}
Daya Guo, Dejian Yang, Haowei Zhang, Junxiao Song, Peiyi Wang, Qihao Zhu,
  Runxin Xu, Ruoyu Zhang, Shirong Ma, Xiao Bi, Xiaokang Zhang, Xingkai Yu, Yu
  Wu, Z.~F. Wu, Zhibin Gou, Zhihong Shao, Zhuoshu Li, Ziyi Gao, Aixin Liu, Bing
  Xue, Bingxuan Wang, Bochao Wu, Bei Feng, Chengda Lu, Chenggang Zhao, Chengqi
  Deng, Chong Ruan, Damai Dai, Deli Chen, Dongjie Ji, Erhang Li, Fangyun Lin,
  Fucong Dai, Fuli Luo, Guangbo Hao, Guanting Chen, Guowei Li, H. Zhang, Hanwei
  Xu, Honghui Ding, Huazuo Gao, Hui Qu, Hui Li, Jianzhong Guo, Jiashi Li,
  Jingchang Chen, Jingyang Yuan, Jinhao Tu, Junjie Qiu, Junlong Li, J.~L. Cai,
  Jiaqi Ni, Jian Liang, Jin Chen, Kai Dong, Kai Hu, Kaichao You, Kaige Gao,
  Kang Guan, Kexin Huang, Kuai Yu, Lean Wang, Lecong Zhang, Liang Zhao, Litong
  Wang, Liyue Zhang, Lei Xu, Leyi Xia, Mingchuan Zhang, Minghua Zhang, Minghui
  Tang, Mingxu Zhou, Meng Li, Miaojun Wang, Mingming Li, Ning Tian, Panpan
  Huang, Peng Zhang, Qiancheng Wang, Qinyu Chen, Qiushi Du, Ruiqi Ge, Ruisong
  Zhang, Ruizhe Pan, Runji Wang, R.~J. Chen, R.~L. Jin, Ruyi Chen, Shanghao Lu,
  Shangyan Zhou, Shanhuang Chen, Shengfeng Ye, Shiyu Wang, Shuiping Yu,
  Shunfeng Zhou, Shuting Pan, S.~S. Li, Shuang Zhou, Shaoqing Wu, Tao Yun, Tian
  Pei, Tianyu Sun, T. Wang, Wangding Zeng, Wen Liu, Wenfeng Liang, Wenjun Gao,
  Wenqin Yu, Wentao Zhang, W.~L. Xiao, Wei An, Xiaodong Liu, Xiaohan Wang,
  Xiaokang Chen, Xiaotao Nie, Xin Cheng, Xin Liu, Xin Xie, Xingchao Liu, Xinyu
  Yang, Xinyuan Li, Xuecheng Su, Xuheng Lin, X.~Q. Li, Xiangyue Jin, Xiaojin
  Shen, Xiaosha Chen, Xiaowen Sun, Xiaoxiang Wang, Xinnan Song, Xinyi Zhou,
  Xianzu Wang, Xinxia Shan, Y.~K. Li, Y.~Q. Wang, Y.~X. Wei, Yang Zhang,
  Yanhong Xu, Yao Li, Yao Zhao, Yaofeng Sun, Yaohui Wang, Yi Yu, Yichao Zhang,
  Yifan Shi, Yiliang Xiong, Ying He, Yishi Piao, Yisong Wang, Yixuan Tan,
  Yiyang Ma, Yiyuan Liu, Yongqiang Guo, Yuan Ou, Yuduan Wang, Yue Gong, Yuheng
  Zou, Yujia He, Yunfan Xiong, Yuxiang Luo, Yuxiang You, Yuxuan Liu, Yuyang
  Zhou, Y.~X. Zhu, Yanping Huang, Yaohui Li, Yi Zheng, Yuchen Zhu, Yunxian Ma,
  Ying Tang, Yukun Zha, Yuting Yan, Z.~Z. Ren, Zehui Ren, Zhangli Sha, Zhe Fu,
  Zhean Xu, Zhenda Xie, Zhengyan Zhang, Zhewen Hao, Zhicheng Ma, Zhigang Yan,
  Zhiyu Wu, Zihui Gu, Zijia Zhu, Zijun Liu, Zilin Li, Ziwei Xie, Ziyang Song,
  Zizheng Pan, Zhen Huang, Zhipeng Xu, Zhongyu Zhang, and Zhen Zhang.
\newblock Deepseek-r1 incentivizes reasoning in llms through reinforcement
  learning.
\newblock \emph{Nature}, 645\penalty0 (8081):\penalty0 633–638, 2025.

\bibitem[Land(1999)]{land1999motion}
Michael~F. Land.
\newblock Motion and vision: why animals move their eyes.
\newblock \emph{Journal of Comparative Physiology A}, 185\penalty0
  (4):\penalty0 341--352, 1999.

\bibitem[Li et~al.(2024)Li, Ge, Ge, Wang, Wang, Zhang, and Shan]{seedbench}
Bohao Li, Yuying Ge, Yixiao Ge, Guangzhi Wang, Rui Wang, Ruimao Zhang, and Ying
  Shan.
\newblock {SEED-Bench}: Benchmarking multimodal large language models.
\newblock In \emph{2024 IEEE/CVF Conference on Computer Vision and Pattern
  Recognition (CVPR)}, pages 13299--13308, 2024.

\bibitem[Li et~al.(2023{\natexlab{a}})Li, Li, Savarese, and Hoi]{blip2}
Junnan Li, Dongxu Li, Silvio Savarese, and Steven Hoi.
\newblock {BLIP-2}: Bootstrapping language-image pre-training with frozen image
  encoders and large language models.
\newblock In \emph{ICML}, 2023{\natexlab{a}}.

\bibitem[Li et~al.(2023{\natexlab{b}})Li, Du, Zhou, Wang, Zhao, and
  Wen]{li2023evaluating}
Yifan Li, Yifan Du, Kun Zhou, Jinpeng Wang, Xin Zhao, and Ji-Rong Wen.
\newblock Evaluating object hallucination in large vision-language models.
\newblock In \emph{Proceedings of the 2023 Conference on Empirical Methods in
  Natural Language Processing}, pages 292--305, Singapore, 2023{\natexlab{b}}.
  Association for Computational Linguistics.

\bibitem[Li et~al.(2025)Li, Gao, Zhao, Wang, Sun, Lyu, Hawkins, Vasconcelos,
  Golan, Luo, and Deng]{li2025core}
Yijiang Li, Qingying Gao, Tianwei Zhao, Bingyang Wang, Haoran Sun, Haiyun Lyu,
  Robert~D. Hawkins, Nuno Vasconcelos, Tal Golan, Dezhi Luo, and Hokin Deng.
\newblock Core knowledge deficits in multi-modal language models.
\newblock In \emph{Forty-second International Conference on Machine Learning},
  2025.

\bibitem[Liu et~al.(2023)Liu, Li, Wu, and Lee]{llava}
Haotian Liu, Chunyuan Li, Qingyang Wu, and Yong~Jae Lee.
\newblock Visual instruction tuning.
\newblock In \emph{NeurIPS}, 2023.

\bibitem[Liu et~al.(2024{\natexlab{a}})Liu, Cheng, Liu, Zhang, Li, Ren, Zou,
  Yang, Su, Zhu, Zhang, Gao, and Li]{llavplus}
Shilong Liu, Hao Cheng, Haotian Liu, Hao Zhang, Feng Li, Tianhe Ren, Xueyan
  Zou, Jianwei Yang, Hang Su, Jun Zhu, Lei Zhang, Jianfeng Gao, and Chunyuan
  Li.
\newblock {LLaVA-Plus}: Learning to use tools for creating multimodal agents.
\newblock In \emph{ECCV}, 2024{\natexlab{a}}.

\bibitem[Liu et~al.(2024{\natexlab{b}})Liu, Duan, Zhang, Li, Zhang, Zhao, Yuan,
  Wang, He, Liu, Chen, and Lin]{mmbench}
Yuan Liu, Haodong Duan, Yuanhan Zhang, Bo Li, Songyang Zhang, Wangbo Zhao, Yike
  Yuan, Jiaqi Wang, Conghui He, Ziwei Liu, Kai Chen, and Dahua Lin.
\newblock {MMBench}: Is your multi-modal model an all-around player?
\newblock In \emph{ECCV}, 2024{\natexlab{b}}.

\bibitem[Lu et~al.(2024)Lu, Bansal, Xia, Liu, Li, Hajishirzi, Cheng, Chang,
  Galley, and Gao]{mathvista}
Pan Lu, Hritik Bansal, Tony Xia, Jiacheng Liu, Chunyuan Li, Hannaneh
  Hajishirzi, Hao Cheng, Kai-Wei Chang, Michel Galley, and Jianfeng Gao.
\newblock {MathVista}: Evaluating mathematical reasoning of foundation models
  in visual contexts.
\newblock In \emph{The Twelfth International Conference on Learning
  Representations}, 2024.

\bibitem[Ma et~al.(2026)Ma, Zhang, Li, Du, Shen, and Liu]{ma2026what}
Yan Ma, Weiyu Zhang, Tianle Li, Linge Du, Xuyang Shen, and Pengfei Liu.
\newblock What does vision tool-use reinforcement learning really learn?
  {D}isentangling tool-induced and intrinsic effects for crop-and-zoom.
\newblock In \emph{Forty-third International Conference on Machine Learning},
  2026.

\bibitem[Mathew et~al.(2021)Mathew, Bagal, Tito, Karatzas, Valveny, and
  Jawahar]{mathew2021infographicvqa}
Minesh Mathew, Viraj Bagal, Rubèn~Pérez Tito, Dimosthenis Karatzas, Ernest
  Valveny, and C.~V Jawahar.
\newblock Infographicvqa, 2021.

\bibitem[{OpenAI}(2025)]{openai2025thinking}
{OpenAI}.
\newblock Thinking with images.
\newblock \url{https://openai.com/index/thinking-with-images/}, 2025.

\bibitem[Qi et~al.(2025)Qi, Ding, Wang, Bai, Lv, Hong, Xu, Hou, Li, Dong, and
  Tang]{cogcom}
Ji Qi, Ming Ding, Weihan Wang, Yushi Bai, Qingsong Lv, Wenyi Hong, Bin Xu, Lei
  Hou, Juanzi Li, Yuxiao Dong, and Jie Tang.
\newblock {CogCoM}: A visual language model with chain-of-manipulations
  reasoning.
\newblock In \emph{The Thirteenth International Conference on Learning
  Representations}, 2025.

\bibitem[Sarch et~al.(2025)Sarch, Saha, Khandelwal, Jain, Tarr, Kumar, and
  Fragkiadaki]{vigorl}
Gabriel~Herbert Sarch, Snigdha Saha, Naitik Khandelwal, Ayush Jain, Michael~J.
  Tarr, Aviral Kumar, and Katerina Fragkiadaki.
\newblock Grounded reinforcement learning for visual reasoning.
\newblock In \emph{The Thirty-ninth Annual Conference on Neural Information
  Processing Systems}, 2025.

\bibitem[Shabtay et~al.(2026)Shabtay, Kimhi, Spector, Haray, Rivlin, Baskin,
  Giryes, and Schwartz]{awares}
Nimrod Shabtay, Moshe Kimhi, Artem Spector, Sivan Haray, Ehud Rivlin, Chaim
  Baskin, Raja Giryes, and Eli Schwartz.
\newblock Look where it matters: High-resolution crops retrieval for efficient
  {VLMs}.
\newblock \emph{arXiv preprint arXiv:2603.16932}, 2026.

\bibitem[Strasburger et~al.(2011)Strasburger, Rentschler, and
  J{\"u}ttner]{strasburger2011peripheral}
Hans Strasburger, Ingo Rentschler, and Martin J{\"u}ttner.
\newblock Peripheral vision and pattern recognition: A review.
\newblock \emph{Journal of Vision}, 11\penalty0 (5):\penalty0 13, 2011.

\bibitem[Su et~al.(2025)Su, Wang, Ren, Lin, and Chen]{pixelreasoner}
Alex Su, Haozhe Wang, Weiming Ren, Fangzhen Lin, and Wenhu Chen.
\newblock {Pixel Reasoner}: Incentivizing pixel space reasoning via
  curiosity-driven reinforcement learning.
\newblock In \emph{The Thirty-ninth Annual Conference on Neural Information
  Processing Systems}, 2025.

\bibitem[Wang et~al.(2025{\natexlab{a}})Wang, Li, Qiao, Wang, Zhao, Sun, Deng,
  Deng, Vasconcelos, and Luo]{luo2025machine}
Bingyang Wang, Yijiang Li, Yitong Qiao, Maijunxian Wang, Tianwei Zhao, Yucheng
  Sun, Binyue Deng, Hokin Deng, Nuno Vasconcelos, and Dezhi Luo.
\newblock Increasing computation resolves conflicts in vision language models.
\newblock \emph{arXiv preprint arXiv:2505.18969}, 2025{\natexlab{a}}.

\bibitem[Wang et~al.(2025{\natexlab{b}})Wang, Wang, Guo, Wang, Wang, Chen, Ma,
  Lan, Yang, Zhang, Liu, and Sun]{wang2025xlrs}
Fengxiang Wang, Hongzhen Wang, Zonghao Guo, Di Wang, Yulin Wang, Mingshuo Chen,
  Qiang Ma, Long Lan, Wenjing Yang, Jing Zhang, Zhiyuan Liu, and Maosong Sun.
\newblock {XLRS-Bench}: Could your multimodal {LLMs} understand extremely large
  ultra-high-resolution remote sensing imagery?
\newblock In \emph{Proceedings of the Computer Vision and Pattern Recognition
  Conference}, pages 14325--14336, 2025{\natexlab{b}}.

\bibitem[Wang et~al.(2026)Wang, Li, Huang, Wang, Wang, Zhang, Zheng, Bai, Kang,
  Feng, Wang, and Zhang]{wang2026treebench}
Haochen Wang, Xiangtai Li, Zilong Huang, Anran Wang, Jiacong Wang, Tao Zhang,
  Jiani Zheng, Sule Bai, Zijian Kang, Jiashi Feng, Zhuochen Wang, and Zhaoxiang
  Zhang.
\newblock Traceable evidence enhanced visual grounded reasoning: Evaluation and
  methodology.
\newblock In \emph{ICLR}, 2026.

\bibitem[Wang et~al.(2024{\natexlab{a}})Wang, Pan, Shi, Lu, Ren, Zhou, Zhan,
  and Li]{mathvision}
Ke Wang, Junting Pan, Weikang Shi, Zimu Lu, Houxing Ren, Aojun Zhou, Mingjie
  Zhan, and Hongsheng Li.
\newblock Measuring multimodal mathematical reasoning with {MATH-Vision}
  dataset.
\newblock In \emph{NeurIPS Datasets and Benchmarks Track}, 2024{\natexlab{a}}.

\bibitem[Wang et~al.(2024{\natexlab{b}})Wang, Bai, Tan, Wang, Fan, Bai, Chen,
  Liu, Wang, Ge, Fan, Dang, Du, Ren, Men, Liu, Zhou, Zhou, and Lin]{qwen2vl}
Peng Wang, Shuai Bai, Sinan Tan, Shijie Wang, Zhihao Fan, Jinze Bai, Keqin
  Chen, Xuejing Liu, Jialin Wang, Wenbin Ge, Yang Fan, Kai Dang, Mengfei Du,
  Xuancheng Ren, Rui Men, Dayiheng Liu, Chang Zhou, Jingren Zhou, and Junyang
  Lin.
\newblock {Qwen2-VL}: Enhancing vision-language model's perception of the world
  at any resolution.
\newblock \emph{arXiv preprint arXiv:2409.12191}, 2024{\natexlab{b}}.

\bibitem[Wang et~al.(2025{\natexlab{c}})Wang, Ding, Zeng, Zhou, Shen, Luo, Yu,
  and Tao]{10.1609/aaai.v39i8.32852}
Wenbin Wang, Liang Ding, Minyan Zeng, Xiabin Zhou, Li Shen, Yong Luo, Wei Yu,
  and Dacheng Tao.
\newblock Divide, conquer and combine: a training-free framework for
  high-resolution image perception in multimodal large language models.
\newblock In \emph{Proceedings of the Thirty-Ninth AAAI Conference on
  Artificial Intelligence and Thirty-Seventh Conference on Innovative
  Applications of Artificial Intelligence and Fifteenth Symposium on
  Educational Advances in Artificial Intelligence}. AAAI Press,
  2025{\natexlab{c}}.

\bibitem[Wu and Xie(2023)]{wu2023vguidedvisualsearch}
Penghao Wu and Saining Xie.
\newblock V*: Guided visual search as a core mechanism in multimodal llms,
  2023.

\bibitem[{xAI}(2024)]{xai2024realworldqa}
{xAI}.
\newblock {RealWorldQA}.
\newblock \url{https://x.ai/news/grok-1.5v}, 2024.
\newblock Accessed: 2026-05-01.

\bibitem[Yang et~al.(2026{\natexlab{a}})Yang, Chen, Dang, Fan, Wang, Li, Miao,
  and Gao]{yang2026hart}
Jiacheng Yang, Anqi Chen, Yunkai Dang, Qi Fan, Cong Wang, Wenbin Li, Feng Miao,
  and Yang Gao.
\newblock {HART}: High-resolution annotation-free reasoning technique through a
  closed-loop framework.
\newblock In \emph{ECCV}, 2026{\natexlab{a}}.

\bibitem[Yang et~al.(2025{\natexlab{a}})Yang, Li, Lai, Wu, Li, Ma, Yu, Zhao,
  and Jia]{visionthink}
Senqiao Yang, Junyi Li, Xin Lai, Jinming Wu, Wei Li, Zejun Ma, Bei Yu,
  Hengshuang Zhao, and Jiaya Jia.
\newblock {VisionThink}: Smart and efficient vision language model via
  reinforcement learning.
\newblock In \emph{The Thirty-ninth Annual Conference on Neural Information
  Processing Systems}, 2025{\natexlab{a}}.

\bibitem[Yang et~al.(2026{\natexlab{b}})Yang, Niu, Liu, Ye, Lin, and
  Yuan]{lookback}
Shuo Yang, Yuwei Niu, Yuyang Liu, Yang Ye, Bin Lin, and Li Yuan.
\newblock {Look-Back}: Implicit visual re-focusing in {MLLM} reasoning.
\newblock In \emph{Proceedings of the AAAI Conference on Artificial
  Intelligence}, pages 11694--11702, 2026{\natexlab{b}}.

\bibitem[Yang et~al.(2025{\natexlab{b}})Yang, Zhao, Wan, and Ye]{subagent}
Wenxi Yang, Yuzhong Zhao, Fang Wan, and Qixiang Ye.
\newblock Thinking with images via self-calling agent.
\newblock \emph{arXiv preprint arXiv:2512.08511}, 2025{\natexlab{b}}.

\bibitem[Yang et~al.(2026{\natexlab{c}})Yang, Zhu, and
  Huang]{yang2026interleaved}
Wenjie Yang, Siqi Zhu, and Zengfeng Huang.
\newblock Position: Your {VLM} may not be thinking with interleaved images.
\newblock In \emph{Forty-third International Conference on Machine Learning
  Position Paper Track}, 2026{\natexlab{c}}.

\bibitem[Ying et~al.(2024)Ying, Meng, Wang, Li, Lin, Yang, Zhang, Zhang, Lin,
  Liu, Lei, Lu, Chen, Xu, Zhang, Zhang, Gao, Wang, Qiao, Luo, Zhang, and
  Shao]{ying2024mmtbench}
Kaining Ying, Fanqing Meng, Jin Wang, Zhiqian Li, Han Lin, Yue Yang, Hao Zhang,
  Wenbo Zhang, Yuqi Lin, Shuo Liu, Jiayi Lei, Quanfeng Lu, Runjian Chen, Peng
  Xu, Renrui Zhang, Haozhe Zhang, Peng Gao, Yali Wang, Yu Qiao, Ping Luo,
  Kaipeng Zhang, and Wenqi Shao.
\newblock {MMT-Bench}: A comprehensive multimodal benchmark for evaluating
  large vision-language models towards multitask {AGI}.
\newblock In \emph{Proceedings of the 41st International Conference on Machine
  Learning}, pages 57116--57198, 2024.

\bibitem[Yu et~al.(2024)Yu, Yang, Li, Wang, Lin, Liu, Wang, and
  Wang]{3692070.3694451}
Weihao Yu, Zhengyuan Yang, Linjie Li, Jianfeng Wang, Kevin Lin, Zicheng Liu,
  Xinchao Wang, and Lijuan Wang.
\newblock Mm-vet: evaluating large multimodal models for integrated
  capabilities.
\newblock In \emph{Proceedings of the 41st International Conference on Machine
  Learning}. JMLR.org, 2024.

\bibitem[Yue et~al.(2024)Yue, Ni, Zhang, Zheng, Liu, Zhang, Stevens, Jiang,
  Ren, Sun, Wei, Yu, Yuan, Sun, Yin, Zheng, Yang, Liu, Huang, Sun, Su, and
  Chen]{mmmu}
Xiang Yue, Yuansheng Ni, Kai Zhang, Tianyu Zheng, Ruoqi Liu, Ge Zhang, Samuel
  Stevens, Dongfu Jiang, Weiming Ren, Yuxuan Sun, Cong Wei, Botao Yu, Ruibin
  Yuan, Renliang Sun, Ming Yin, Boyuan Zheng, Zhenzhu Yang, Yibo Liu, Wenhao
  Huang, Huan Sun, Yu Su, and Wenhu Chen.
\newblock {MMMU}: A massive multi-discipline multimodal understanding and
  reasoning benchmark for expert {AGI}.
\newblock In \emph{2024 IEEE/CVF Conference on Computer Vision and Pattern
  Recognition (CVPR)}, pages 9556--9567, 2024.

\bibitem[Zhang et~al.(2026{\natexlab{a}})Zhang, Zhong, Xia, Liu, Yu, Li, He,
  She, Wang, and Jiang]{cmmcot}
Guanghao Zhang, Tao Zhong, Yan Xia, Mushui Liu, Zhelun Yu, Haoyuan Li, Wanggui
  He, Dong She, Yi Wang, and Hao Jiang.
\newblock {CMMCoT}: Enhancing complex multi-image comprehension via multi-modal
  chain-of-thought and memory augmentation.
\newblock In \emph{Proceedings of the AAAI Conference on Artificial
  Intelligence}, pages 12430--12438, 2026{\natexlab{a}}.

\bibitem[Zhang et~al.(2025{\natexlab{a}})Zhang, Gao, Zhang, Li, Zhang, Liu,
  Yuan, Wu, Jia, Zhu, and Li]{cof}
Xintong Zhang, Zhi Gao, Bofei Zhang, Pengxiang Li, Xiaowen Zhang, Yang Liu, Tao
  Yuan, Yuwei Wu, Yunde Jia, Song-Chun Zhu, and Qing Li.
\newblock Adaptive {Chain-of-Focus} reasoning via dynamic visual search and
  zooming for efficient {VLMs}.
\newblock \emph{arXiv preprint arXiv:2505.15436}, 2025{\natexlab{a}}.

\bibitem[Zhang et~al.(2025{\natexlab{b}})Zhang, Zhang, Tian, Fu, Zhang, Wu, Li,
  Wang, Wen, Zhang, Wang, Jin, and Tan]{mmerealworld}
Yi-Fan Zhang, Huanyu Zhang, Haochen Tian, Chaoyou Fu, Shuangqing Zhang, Junfei
  Wu, Feng Li, Kun Wang, Qingsong Wen, Zhang Zhang, Liang Wang, Rong Jin, and
  Tieniu Tan.
\newblock {MME-RealWorld}: Could your multimodal {LLM} challenge
  high-resolution real-world scenarios that are difficult for humans?
\newblock In \emph{The Thirteenth International Conference on Learning
  Representations}, 2025{\natexlab{b}}.

\bibitem[Zhang et~al.(2026{\natexlab{b}})Zhang, Lu, Yin, Fu, Chen, Hu, Wen,
  Jiang, Liu, Zhang, Fan, Chen, Chen, Ding, Tang, Zhang, Wang, Yang, Gao, and
  Zhou]{thyme}
Yi-Fan Zhang, Xingyu Lu, Shukang Yin, Chaoyou Fu, Wei Chen, Xiao Hu, Bin Wen,
  Kaiyu Jiang, Changyi Liu, Tianke Zhang, Haonan Fan, Kaibing Chen, Jiankang
  Chen, Haojie Ding, Kaiyu Tang, Zhang Zhang, Liang Wang, Fan Yang, Tingting
  Gao, and Guorui Zhou.
\newblock Thyme: Think beyond images.
\newblock In \emph{The Fourteenth International Conference on Learning
  Representations}, 2026{\natexlab{b}}.

\bibitem[Zheng et~al.(2026)Zheng, Yang, Hong, Zhao, Xu, Yang, Shen, and
  Yu]{deepeyes}
Ziwei Zheng, Michael Yang, Jack Hong, Chenxiao Zhao, Guohai Xu, Le Yang, Chao
  Shen, and Xing Yu.
\newblock {DeepEyes}: Incentivizing ``thinking with images'' via reinforcement
  learning.
\newblock In \emph{The Fourteenth International Conference on Learning
  Representations}, 2026.

\end{thebibliography}
}

\clearpage
\onecolumn
\appendix
\setcounter{table}{0}
\setcounter{figure}{0}
\setcounter{equation}{0}
\renewcommand{\thetable}{S\arabic{table}}
\renewcommand{\thefigure}{S\arabic{figure}}
\renewcommand{\theequation}{S\arabic{equation}}
\begin{center}
  \Large\textbf{Appendix}
\end{center}
\vspace{0.5em}

\section{Reproductions}
\label{app:repro}

We reproduce each framework of the paper with its released code and
compare the result with the published numbers, namely Thyme SFT
(App.~\ref{app:thyme_repro}), DeepEyes (App.~\ref{app:deepeyes_repro}),
Chain-of-Focus (App.~\ref{app:cof_repro}) and the RL stage of HART
(App.~\ref{app:hart_repro}). Every retrain of Section~\ref{sec:training}
uses the recipe of its framework given below.

\subsection{Thyme SFT}
\label{app:thyme_repro}

\paragraph{Setup.}
We retrain Thyme's two-stage SFT on the full released datasets following
the published recipe~\citep{thyme}. We freeze the vision encoder and train
for three epochs with an effective batch size of $128$, a learning rate
of $1\mathrm{e}{-5}$, a maximum sequence length of $10{,}240$ and
\texttt{bfloat16} precision, with up to three seeds. The retrained checkpoint is evaluated on
V*Bench, HRBench8K, the perception split of MME-RealWorld, HallusionBench
and RealWorldQA and compared with the published results
(Table~\ref{tab:thyme_repro}).

\begin{table}[h]
\centering
\small
\setlength{\tabcolsep}{4pt}
\caption{\textbf{Thyme SFT reproduction.} ``Ours'' is our retrained
checkpoint and $\Delta$ is Ours $-$ Paper (\%).}
\label{tab:thyme_repro}
\begin{tabular}{l c c c}
\toprule
\textbf{Benchmark} & \textbf{Paper} & \textbf{Ours} & $\Delta$ \\
\midrule
V\textsuperscript{*}Bench & 78.53 & 79.06 & $+0.53$ \\
HRBench\,8K               & 65.12 & 66.88 & $+1.76$ \\
MME-RealWorld (Perc.)     & 50.47 & 49.08 & $-1.39$ \\
HallusionBench            & 52.88 & 52.81 & $-0.07$ \\
RealWorldQA               & 69.67 & 69.15 & $-0.52$ \\
\midrule
Mean absolute $\Delta$ & & & $0.85$ \\
\bottomrule
\end{tabular}
\end{table}

Thyme SFT is reproduced on all five benchmarks. Our retrain is within
$1.76\%$ of the published value on every benchmark, with a mean absolute
difference of $0.85\%$.

\subsection{DeepEyes}
\label{app:deepeyes_repro}

\paragraph{Setup.}
We retrain DeepEyes from Qwen2.5-VL-7B on the released $47$k dataset
using the released configuration, with generation modified to stop at the
end of each grounding step so that focus is executed. We train with GRPO, $16$
rollouts per question, at most five rounds and a learning rate of
$1\mathrm{e}{-6}$. Checkpoints are taken at step $100$ for three runs. We
evaluate the first run with the full pipeline, and the base model, on the
full HR-Bench 4K and 8K sets ($800$ questions each) and compare them with the
numbers published by~\citet{deepeyes} (Table~\ref{tab:deepeyes_repro}).

\begin{table}[!htbp]
\centering
\small
\setlength{\tabcolsep}{6pt}
\caption{\textbf{DeepEyes reproduction.} ``Published'' gives the
DeepEyes-7B and Qwen2.5-VL-7B rows of the original paper. ``Ours'' is the
first run of our retrain with the full pipeline and our evaluation of the
base model, on the full HR-Bench sets of $800$ questions. $\Delta$ is Ours
$-$ Published. All values are in per cent.}
\label{tab:deepeyes_repro}
\begin{tabular}{l l c c c}
\toprule
\textbf{Model} & \textbf{Benchmark} & \textbf{Published} & \textbf{Ours} & \textbf{$\Delta$} \\
\midrule
DeepEyes (our retrain) & HR-Bench 4K & 75.10 & 75.00 & $-0.10$ \\
 & HR-Bench 8K & 72.60 & 72.12 & $-0.48$ \\
\midrule
Qwen2.5-VL-7B (base) & HR-Bench 4K & 68.80 & 69.62 & $+0.82$ \\
 & HR-Bench 8K & 65.30 & 67.38 & $+2.08$ \\
\bottomrule
\end{tabular}

\end{table}

DeepEyes is reproduced on both HR-Bench sets. Our retrain is within
$0.48\%$ of the published score on each, and our evaluation of the base
model is within $2.08\%$.

\subsection{Chain-of-Focus}
\label{app:cof_repro}

\paragraph{Setup.}
We warm-start from the released CoF SFT checkpoint and retrain with the
AGAR objective stated in the paper~\citep{cof}. We use a learning rate of
$1\mathrm{e}{-6}$, a global batch size of $32$, six rollouts per prompt,
a KL coefficient of $0.001$ and seed 42. Both the authors'
released RL checkpoint and our best-validation checkpoint are evaluated with
the authors' unmodified greedy, six-round TWI loop on the full benchmark
sets (Table~\ref{tab:cof_hrbench_repro}).

\begin{table}[h]
\centering
\small
\setlength{\tabcolsep}{5pt}
\caption{\textbf{Chain-of-Focus HR-Bench reproduction.} Each set contains $800$
questions ($200$ questions with four cyclic option permutations). FSP is fine-grained
single-instance perception and FCP is fine-grained cross-instance perception.}
\label{tab:cof_hrbench_repro}
\begin{tabular}{l l c c c}
\toprule
\textbf{Res.} & \textbf{Metric} & \textbf{Paper} \citep{cof} &
\textbf{Released ckpt + our eval} & \textbf{Our retrain + our eval} \\
\midrule
\multirow{3}{*}{4K} & FSP     & 88.3 & 88.25 & 89.75 \\
                    & FCP     & 58.8 & 55.50 & 54.25 \\
                    & Overall & 73.5 & 71.88 & 72.00 \\
\midrule
\multirow{3}{*}{8K} & FSP     & 85.3 & 84.00 & 84.75 \\
                    & FCP     & 50.0 & 55.00 & 55.75 \\
                    & Overall & 67.6 & 69.50 & 70.25 \\
\bottomrule
\end{tabular}
\end{table}

Chain-of-Focus RL is reproduced on both benchmark families. The released
checkpoint and our retrain are within $2.65\%$ of the published overall
scores.

\subsection{HART AP-GRPO}
\label{app:hart_repro}

\paragraph{Setup.}
We retrain HART's AP-GRPO reinforcement-learning stage from
Qwen2.5-VL-7B-Instruct with the released code and the published
recipe~\citep{yang2026hart}, on a single GPU, as in the released script. We train LoRA
adapters (rank $8$, $\alpha = 32$) on the query and value projections for
one epoch over the $10{,}000$-sample RL set, with a learning rate of
$1\mathrm{e}{-5}$, three rollouts per prompt (one prompt per step,
$10{,}000$ steps), the AP-GRPO weighting coefficient $k = 0.6$, no KL
penalty ($\beta = 0$), a maximum completion length of $512$,
\texttt{bfloat16} precision and seed $42$. The retrained checkpoint is
evaluated on MME-RealWorld-Lite and TreeBench with the authors' evaluation
protocol and compared with the published AP-GRPO results
(Table~\ref{tab:hart_repro}).

\begin{table}[h]
\centering
\small
\setlength{\tabcolsep}{4pt}
\caption{\textbf{HART AP-GRPO reproduction.} ``Ours'' is our retrained
checkpoint and $\Delta$ is Ours $-$ Paper (\%).}
\label{tab:hart_repro}
\begin{tabular}{l c c c}
\toprule
\textbf{Benchmark} & \textbf{Paper} & \textbf{Ours} & $\Delta$ \\
\midrule
MME-RealWorld-Lite & 51.22 & 51.12 & $-0.10$ \\
TreeBench          & 40.49 & 40.25 & $-0.24$ \\
\midrule
Mean absolute $\Delta$ & & & $0.17$ \\
\bottomrule
\end{tabular}
\end{table}

HART's AP-GRPO stage is reproduced on both benchmarks. Our retrain is
within $0.24\%$ of the published value on each benchmark, with a mean
absolute difference of $0.17\%$.
\section{Benchmarks}
\label{app:bench}

Table~\ref{tab:bench_source} lists the source, answer format and number of
questions of every benchmark used in the ablations.

\begin{table}[h]
\centering
\small
\setlength{\tabcolsep}{4pt}
\caption{Per-benchmark sourcing, split, and sample size used in the
ablations of this paper. $\rho$ is the mean image area of the questions
used, in megapixels.}
\label{tab:bench_source}
\begin{tabular}{l c c r p{0.50\linewidth}}
\toprule
\textbf{Benchmark} & $\rho$ (Mpx) & \textbf{Format} & $n$ & \textbf{Note} \\
\midrule
HRBench8K  & 38.7 & 4-opt MC & 300 & 300 rows: 65 single- and 10 cross-instance questions, each in four option orders. \\
HRBench4K  & 15.1 & 4-opt MC & 300 & Same selection as HRBench8K. \\
MME-RWL    &  8.6 & MC + free & 300 & 300 rows of MME-RealWorld-Lite (autonomous-driving and remote-sensing perception). \\
VStarBench &  3.5 & 4-opt MC & 191 & Full set. \\
RWQA       &  1.32 & 4-opt MC & 300 & 300 rows of RealWorldQA. \\
MMVet      &  1.18 & free     & 218 & Full set, free-form answers. \\
MMMU(val)  &  0.60 & 4-opt MC & 300 & 300 rows of the validation split (five of six disciplines). \\
MathVista  &  0.50 & MC + free & 300 & 300 rows of testmini. \\
MathVision &  0.48 & MC + free & 300 & Sample of testmini stratified by category. \\
POPE       &  0.26 & yes/no   & 300 & Rows 2--301, covering all three subsets. \\
SEEDBench  &  0.19 & 4-opt MC & 300 & 300 rows of the image subset. \\
MMStar     &  0.18 & 4-opt MC & 300 & 300 rows (coarse and fine-grained perception). \\
MMBench    &  0.13 & MC       & 300 & 300 rows of the English dev split. \\
\bottomrule
\end{tabular}
\end{table}

\section{Super-Resolution}
\label{app:sr_settings}

Super-resolution uses Swin2SR~\citep{swin2sr} with an upscaling ratio of
$4\times$, applied either to the input image or to the returned crops. The
bicubic control resizes the same image by the same ratio.

\end{document}